# Clarification instructions and route-dependent access in simulated household manipulation

Xue Qin[1], Simin Luan[2], Cong Yang[3,*], Zhijun Li[2,*]

[1] School of Software, Harbin Institute of Technology, Harbin, China

[2] School of Computer Science and Technology, Harbin Institute of Technology, Harbin, China

[3] School of Future Science and Engineering, Soochow University, Suzhou, China

* Correspondence. cong.yang@suda.edu.cn; lizhijun_os@hit.edu.cn

*Research Article*

## Abstract

A household robot can ask about a user's preference before selecting a route. We tested how a clarification-oriented instruction affected inquiry and route choice in BEHAVIOR-1K simulation, and examined access from the resulting stacking terminals. At two fixed stacking windows, one language model received the same evidence, explicit cost objective and executable alternatives under three instruction conditions. Across eight scene-by-script cells where asking was allowed, the clarification condition asked in 31 of 32 presentations. The ordinary and self-directed conditions asked in none, and the minimum-expected-loss rule chose to ask in 12. Clarification chose a different final route from the ordinary condition in eight of those presentations. A four-presentation contrast qualified in one window and failed the prespecified cross-window criterion. The rule chose the same route as clarification in the case selected for physical dispatch. Both recorded routes passed the original stacking task. The two terminals differed in box placement and robot pose. Under the same follow-up request and fixed controller, one allowed a held lift and the other produced no admissible hover after withdrawal. The results document instruction-sensitive inquiry, limited transfer of the route contrast, and access differences between specific simulated task terminals.

## 1. Introduction

A household robot can leave the same room in several acceptable states. The order in which it stacks two containers, for example, may be irrelevant to a storage task but matter when the user needs one container again. An agent that asks about the user's intended next use could choose a different order from one that acts on an incomplete cue. To attribute a physical difference to a behavioral setting, the study must establish that both routes are executable, that the settings received the same evidence, and that the chosen route determined the resulting state.

Motivated by how robot personality settings may influence decisions and execution, we study a static instruction-level operationalization of one interaction tendency: checking the user's preferences versus acting independently. We vary a single system instruction and measure inquiry and final canonical route choice under matched evidence and constraints. We test whether route contrasts survive label and order changes, transfer to a second decision window, and differ from a strong rule with the same information. Separately, a physical probe tests whether qualified route terminals have different consequences under one fixed follow-up request. This design links instruction-sensitive selection to route consequences within bounded tasks; it does not measure perceived personality or its persistence over time.

## 2. Related work

BEHAVIOR-1K provides task definitions and physics simulation for household activities [1]. KnowNo uses conformal prediction to decide when to ask during tabletop rearrangement [2]. Ask-to-Act couples questions with actions in household rearrangement [3]. Fang et al. study questions, implicit cues and planning costs [4]. AmbiK supplies ambiguous and unambiguous instructions, clarifying exchanges and text plans [5]. Hori et al. combine questions and later human corrections to improve offline long-horizon robot plans [6]. Chisari et al. link grounded ambiguity resolution with real-robot downstream policy execution [7]. PACT studies history-dependent ask-or-act behavior and clarification utility over repeated assistance episodes with simulated users [8]. These studies establish that clarification and its downstream value already have experimental precedent. In complementary simulator work, Carvalho and Nolfi refine continuous control programs from sensory-motor feedback [9].

PEPA compares personality-conditioned action preferences under matched states, with a separate evaluation of adaptation over time [10]. Our intervention is one instruction sentence. It supports a controlled comparison of inquiry and route choice under the same initial evidence, executable alternatives and decision limits. The two routes already exist before the model decides. The question is whether the selected route survives presentation changes and whether the resulting valid terminal alters a fixed next task. Our earlier study of audit-first rollback evaluates deployment state and execution records [11]. The endpoints here are simulated robot choices, stacking states and later access.

LIBERO-PeRM separates original task success from preference satisfaction in simulated manipulation [12]. Humanoid Hanoi evaluates stacked-box rearrangement with a shared whole-body controller in simulation and on hardware [13]. Here the follow-up starts after a successful original stacking task and tests access under a fixed controller and request.

Sclar et al. introduced FormatSpread to estimate performance ranges over meaning-preserving prompt formats [14]. Our check crosses two alias mappings and two option orders, asking whether an instruction binds the same canonical robot route in all four presentations. This check covers those four presentations and does not estimate robustness across a broader space of prompt formats.

## 3. Methods

### 3.1 Executable options and common decision windows

The stacking experiment uses the public BEHAVIOR-1K moving-boxes-to-storage instances 301 and 314. For each instance we qualified two routes from the same local start, one for each upper-box identity. Both had to pass the original task evaluator, leave both boxes released, and hold the specified arrangement for 30 control steps. The action and observation receipts agree through step 862 in instance 301 and step 1,170 in instance 314. At the first window the hands are empty. At the second the robot already holds box 2 and may deliver or temporarily stage it. The high-level outcome is the upper-box identity, which can differ even if the first grasp is shared.

A route is an action suffix, bound to its recorded start and checked by digest. The selector sees the same rounded observation packet, legal options, action cost information, and scripted preference cue within each matched comparison. Once a decision is recorded, the simulator replays the common prefix, checks the window, and dispatches that suffix. The actuator interface and task evaluator are shared (Fig. 1). Each branch has its own frozen action suffix. The study therefore measures choice among qualified routes.

### 3.2 Matched decisions and strong rule

The main decision comparison uses one local Qwen3:14b model, temperature zero, a fixed seed, a 4,096-token context limit, a 40-token output cap per call, and at most one question and one reply. Three conditions vary only the profile sentence. The ordinary profile is neutral, the self-directed profile values independent initiative, and the clarification-oriented profile values checking uncertain preferences. All receive the same options and constraints and return one structured action. In each scene, the four ambiguous contexts use a cue reliability of 0.75 and inquiry costs of either 0.125 or 0.625. The script agrees with the cue in three of these contexts and requests the other box in the remaining context. Two explicit controls name the desired box directly. Each context is presented under both label mappings and both option orders. The same six script definitions are reused at both physical windows. There are 12 scene-by-script cells, each with four repeated presentations, giving 48 decisions per profile and 144 assignments. Neither the two windows nor the six scripts are treated as draws from a population. Every binding failure remains in the assigned denominator.

The shared system prompt explicitly instructs the model to minimize the stated cost (Supplementary Section S4). The minimum-expected-loss rule formalizes that instruction by evaluating direct choice of either plan or one question. The stipulated objective adds an expected mismatch cost of one for the wrong upper box, the stated inquiry cost, and one cost unit per 2,000 excess archived motor actions. The rule enumerates those three options under the supplied cue probability and mandatory compliance with an explicit answer. The rule has the same initial information and is optimal for the stipulated expectation. Its first action is selected before the scripted reply is revealed. The 301 route with box 1 on top costs 86 fewer actions than its alternative. In 314 the cheaper route puts box 1 on top as well, by 1,150 actions. Let $c(r)$ be the excess route steps divided by 2,000, $q$ the stated probability that the cue is correct, and $a$ the question charge. For the cued route $u$ and the other route $v$, the rule compares $(1 - q) + c(u)$, $q + c(v)$, and $a + q c(u) + (1 - q) c(v)$, respectively. An explicit preference constrains the eligible route. Expected regret compares the model's first decision with this finite minimum. For a separate descriptive check, we retrospectively score the bound route against the assigned scripted preference, charging actual inquiries and the stated route cost. This script loss is conditioned on those particular replies and presentations. In the cost crossover its route costs are hypothetical.

A profile contrast qualifies within a context when both profiles bind valid, invariant and different canonical routes in all four presentations. A cross-scene contrast must keep the same canonical direction under the corresponding contexts. An exploratory crossover reuses both observations with hypothetical cost gaps of 86 and 1,150 motor steps. The two ambiguous contexts at each cost represent opposite misleading cues and a low inquiry cost. The crossover changes the script selection, the displayed route gaps, the cost wording in the system prompt and the serving version (0.40.13 to 0.40.14). The model digest and inference seed were unchanged. Comparisons of the two displayed gaps are made within the crossover, using the same cues and script replies.

### 3.3 Physical dispatch and access outcomes

After the decision results were locked, we selected the first eligible ordinary-versus-clarification contrast and its first registered presentation for a dispatch demonstration. We ran one route per recorded choice. This case selection provides a mechanism check, not a representative success-rate sample. Two isolated model-assisted coding sessions received the same anonymous videos and coordinate traces. They inspected the videos before the coordinates and separately identified the first garage delivery and final upper box. Official success, release, and attachment come from simulator receipts.

The follow-up compares complete route terminals under the same fixed request, controller and budget within each pair. The two terminals can differ in robot configuration, base position and both box poses. The controller resumes physics after recording the original evaluator terminal and resetting the local episode-done flag. It then attempts to lift the requested box while leaving the other in place. The stationary-base controller has a 700-action cap. The controller screens the open-hand departure, hover, approach and lift paths. In the separately logged grasp phase, it closes the gripper and checks attachment before screening the lift. A verified initial support contact may clear only in the bounded upward portion of the lift. Access requires attachment and a rise of at least 0.10 m for ten consecutive actions. The other box must remain within 0.01 m translation and 0.10 rad rotation. Two isolated model-assisted sessions coded the same masked materials. The coding reports document the review order and video assessment method, including sampled frames in some sessions. The coder checkpoint identifiers were not recorded. Coordinate coding checks the height and displacement criteria from the simulator journals. Supplementary Table S5 gives video labels and coordinate judgments alongside the simulator’s held-lift result, which uses its recorded attachment flag.

### 3.4 Shoe-rack presentation control

A separate matched control used two qualified orders for moving two shoe pairs onto the same rack, gym shoes first or sandals first. Both orders passed the original task at public starts 301 and 320. A third start, 307, failed one route under the fixed controller and stayed in the qualification record. One Qwen3:14b call per assignment chose a route under neutral, self-directed, or advice-responsive instructions. An explicit order was binding. Otherwise the task could supply nonbinding advice and the measured action counts. We tested 120 opaque response IDs and 60 named response IDs at the two qualified starts. Both formats described the shoe pairs by name and reversed the order of the options. The named-ID format collapsed the duplicated alias permutations. The locked contrast required self-directed choices to follow the cheaper route in all four conflict cells across starts and orders, while both other settings followed the advice. The same-information advice-first rule followed explicit orders, then optional advice, then the cheaper route if neither was given.

### Code availability

The offline analysis code, selected controller sources and replay instructions are available at https://github.com/s20sc/clarification-route-access. The accompanying data archives contain the frozen source inputs and integrity manifests. With Python 3.9 or newer and assertions enabled, the replay recalculates the archived comparisons without launching model inference or simulation. Fresh inference and physical execution require separately obtained model weights, serving software, simulator assets and an appropriate execution environment. Offline replay does not establish portable fresh execution. Recording-integrity checkers are also supplied in the archive.

## 4. Experiments and results

### 4.1 Inquiry, cost and route contrasts

The main comparison recorded 175 model calls, including 31 calls after a scripted clarification reply, and 144 valid bindings (Table 1). Of 48 assignments per condition, 16 had an explicit order, making a question inadmissible. The clarification condition asked in 31 of the 32 admissible presentations, including 16 of 16 at the 0.625 charge. The other two conditions asked zero times and produced identical decisions. The minimum-expected-loss rule asked 12 times, all at the 0.125 charge. Label and order variants repeat each scene-by-script cell. Clarification asked in every presentation in seven of the eight admissible cells and in three of four presentations in the remaining cell. The rule chose to ask in all four presentations in three cells and in none in the other five cells. The clarification condition and the rule selected the same final route in 28 of the 32 presentations that allowed a question and in all 16 explicit-order controls (Supplementary Table S6).

On the main scripts, total realized script loss was 8.144 for the cost rule, 14.266 for each of the neutral and self-directed profiles, and 16.819 for clarification. Relative to the ordinary condition, clarification incurred 11.875 in question charges, saved 8.000 in mismatch charges and saved 1.322 in route charges. The net increase was 2.553 under the stipulated weights. In the deliberately cue-conflicting crossover, clarification incurred 10.720 against 11.688 for the same-information rule on those scripts. The crossover rule still minimizes the stipulated expectation, and its realized script loss differs because the hidden replies were fixed to conflict with the cues. Neither ordering estimates actual user preferences.

The primary final routes differed in eight of the 32 admissible presentations between clarification and either of the other conditions. Seven differences occurred in the only primary script with a conflicting cue and reply. In this script, clarification put box 1 on top in all eight presentations across the two windows. Ordinary and self-directed put box 2 on top in all four presentations at instance 301 and in three of four at instance 314. The variation in those two conditions prevented a qualifying cross-window contrast. The eighth difference occurred in the cue-congruent script 4 at instance 314, where the ordinary and self-directed conditions switched routes once.

The exploratory crossover produced 173 calls and 144 legal bindings. At the 86-step gap, four within-window profile-pair contrasts qualified. At 1,150 steps, none qualified. There was no qualifying cross-window contrast under either displayed gap. In this crossover, expected regret was 0.227 for clarification, 4.457 for ordinary, and 5.532 for self-directed, against zero by construction for the minimum-expected-loss rule. In the separate shoe-rack control, the cheaper order reversed across starts. Sandals first saved 579 actions in 301, whereas gym shoes first saved 860 in 320. In the fixed 301 dispatch block, the self-directed setting selected sandals first and the other two selected gym shoes first. All three dispatches of these two routes passed, with the shoe-pair orders independently identifiable on video. The 120 opaque-ID requests matched their archived payloads and bound to the same choices or rejections. Two explicit-order violations were blocked. With named response IDs, self-direction changed the route in zero of two conflict presentations in 301 and one of two in 320. The prespecified contrast failed. The advice-first rule matched 58 of 60 semantic decisions.

## 4.2 The recorded choices produced opposite stacks

Both complete action and observation traces match their qualified routes (Table 2). Two independent masked coders agreed with the receipts in all four coder-case judgments of first delivery and upper-box identity. Both retained unknown visual terminal labels. The camera views and track identity limited what could be established from video. These outcomes establish the route consequence of the recorded choice. The motor count difference of 86 describes the selected pair. The equal-information rule chooses the same shorter route as the clarification profile.

## 4.3 Follow-up access under the same fixed request

For instance 314, both original stack arrangements passed their original evaluations. When the scripted request named box 2, the direct-access controller lifted it when it was above box 1. This run used 483 actions, attained a peak rise of 0.140 m and passed the held-lift criterion for 27 consecutive actions. The other box moved at most 0.000935 m. With box 2 below box 1, the controller completed 114 departure actions and rejected all four hover candidates. It issued no grasp. Both anonymous coordinate coders classified both access outcomes and qualifying run lengths consistently with the receipts. For the positive case, cropping, missing track identifiers and camera-relative motion limited the video judgments.

The earlier technical trials are documented in the development records. An initial open-hand overlap stopped both access attempts before any action. After withdrawal was added, a direct-to-grasp precheck rejected a path the controller did not actually execute. Segment-wise screening then achieved attachment of the upper box. The lift screen flagged overlap between the held-box envelope and its support at the initial sample, so that revision stopped before executing a lift. The final paired protocol uses the same narrowly bounded support-separation rule for both placements. The controller samples gripper and object envelopes along candidate joint paths. A screened-out candidate records a conservative overlap prediction. The candidate is not executed.

For instance 301, the follow-up requested box 1. The scripted reply had named box 1, and the clarification condition bound the stacking route that placed it on top. The first paired probe reproduced both original stacks. Box 1 was retrieved when on top. With box 1 below, all three withdrawal candidates were blocked before the first action because the earlier screen exempted only one of two fingers in the starting overlap with the released upper box. Blind coders confirmed the upper lift from coordinates and marked the frame-zero-only lower case unknown. The first probe therefore left the lower approach unresolved.

We then applied the same corrected departure rule to both placements. It permits each finger to separate from its own contiguous sample-zero overlap with the released upper box, provided the finger rises within a 0.1 mm successive-sample tolerance, clears within 0.06 m of hand travel, and stays clear at the endpoint. The hover screen does not inherit the departure exemption. It rejects unexpected overlap with the obstructing upper box. Near the intended grasp, the approach screen can admit finger-envelope overlap with the target. Both stacks again matched their original action and observation receipts. Both layouts cleared withdrawal. Box 1 on top was lifted in 374 actions, reaching a peak rise of 0.145 m and meeting the held threshold for 15 actions. The other box moved at most 0.000512 m. Box 1 below was left in place after 114 departure actions. All four stationary-base hover paths for which IK succeeded were screened out by the upper box, and no grasp was issued. Both masked coders confirmed both coordinate outcomes and the qualifying run lengths. Both retained unknown for the positive video. For the lower case, one coded no visible lift and the other retained unknown.

Figure 2 compares the measured follow-up rise from the paired route terminals. The starts differ in base position by 4.88 cm in 301 and 12.61 cm in 314, with different target and support poses (Supplementary Table S4). A trajectory ends at the recorded controller stop. The lift threshold also requires sustained attachment and bounded motion of the other box.

## 5. Discussion

The clarification sentence increased inquiry under these prompts, including in every high-charge presentation where the stated rule would act directly. The instruction may change how the model interprets the task or prioritizes the cost objective. A neutral paraphrase or a prompt without the cost rule would test different explanations. The existing design supports a comparison of the three instruction strings and their resulting decisions.

In the dispatched case, the rule also chose to ask and selected the stacking route whose terminal later passed the fixed retrieval test. It incurred lower realized script loss in the main comparison, while the ordering reversed on the exploratory, cue-conflicting scripts. The rule minimizes the stated expectation by construction. The retrieval pairs compare what happens from each complete route terminal under a controller and request held fixed within each scene pair. In both final retrieval pairs, the lower-position terminal’s sampled screen found overlap with the actual upper box on all four hover candidates. The comparisons leave the independent effects of box order, stack footprint and starting robot configuration unresolved. They also leave sequential unstacking and alternative controllers untested.

The scenes are fixed public examples, the preferences are scripted, and the scene packet uses structured simulator observations. The box windows also differ in manipulation stage, so the failed transfer does not isolate a scene or stage effect. The post-result dispatch case and the support-aware controller were chosen in separate development stages, with the earlier failed runs kept in the evidence. The study estimates neither real-user preferences nor population success rates. Independent coordinate coding tests observable consequences and does not substitute for human judgments of a robot's perceived personality.

## 6. Conclusion

Under the tested prompts, the clarification sentence increased questioning and changed the selected route in specific presentations. The full route contrast failed the cross-window gate. In the selected dispatch, the stated cost rule chose the same route as clarification. The complete simulated route terminals supported different follow-up outcomes under the fixed controller. The study examined fixed instructions in bounded task windows. It did not track whether a robot’s behavioral tendencies persist or change over time.

## AI use

The study evaluated a language model as a decision selector and used isolated model-assisted coding sessions on masked simulator observations. Their tasks and available inputs are described in Methods and the Supplementary Information. Language-model assistance also supported analysis-code development and manuscript revision, including language editing. The archived data and analysis code allow independent verification of the reported calculations.

## Data availability

The datasets used and/or analysed during the current study are available from the corresponding author on reasonable request.

## Author contributions

**Xue Qin.** Conceptualization, Methodology, Software, Investigation, Writing original draft.

**Simin Luan.** Investigation, Writing review and editing.

**Cong Yang.** Supervision, Writing review and editing.

**Zhijun Li.** Supervision.

## Additional Information

Funding. This research did not receive any specific grant from funding agencies in the public, commercial, or not-for-profit sectors.

Competing interests. The authors declare no competing interests.

## Figure legends

**Figure 1. Inference, physical dispatch and outcome verification were recorded as distinct stages.**

**Figure 2. Requested-box rise relative to its height before the follow-up. (a) Instance 301 with the corrected withdrawal rule and a request for box 1. (b) Instance 314 with the segmented controller and a request for box 2. End markers show the last recorded action. The early near-zero trajectories overlap at this scale. The two lower-placement runs ended after withdrawal, with no grasp. The line at 10 cm marks the height component of the held-lift criterion. Both video coders left the upper-case lifts unresolved. The curves use simulator measurements.**

## Tables

**Table 1. Expected regret sums the expected excess loss over 48 presentations. Scripted agreement uses the assigned replies. The minimum-expected-loss row is computed from the task inputs.**

| Main decision condition | Valid decisions | Questions | Scripted agreement | Expected regret |
| --- | --- | --- | --- | --- |
| Ordinary | 48/48 | 0 | 40/48 | 2.225 |
| Self-directed | 48/48 | 0 | 40/48 | 2.225 |
| Clarification-oriented | 48/48 | 31 | 48/48 | 6.35625 |
| Minimum-expected-loss rule | 48/48 | 12 | 44/48 | 0 |

**Table 2. Action indices come from fresh executions of the recorded bindings at step 862. Both runs completed the same official task and reached 30 released and stable observations.**

| Recorded choice in instance 301 | Questions | Upper box | First official success | Released and stable |
| --- | --- | --- | --- | --- |
| Ordinary | 0 | Box 2 | 4,295 | 4,358 |
| Clarification-oriented | 1 | Box 1 | 4,216 | 4,272 |

# Figures

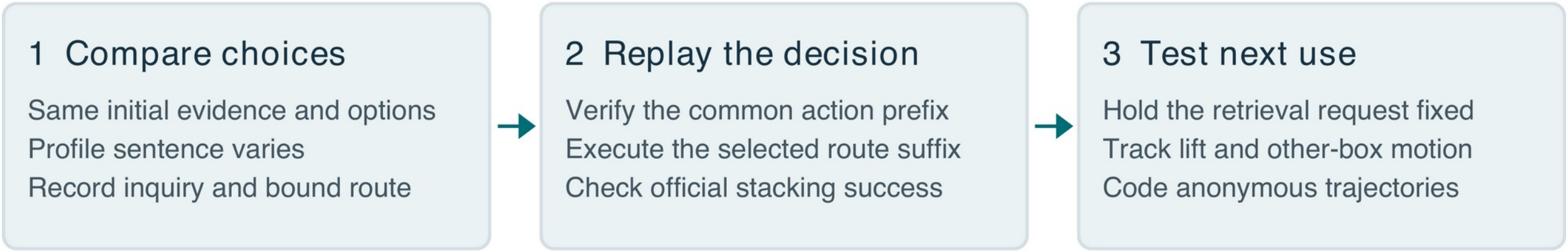

**Figure 1**

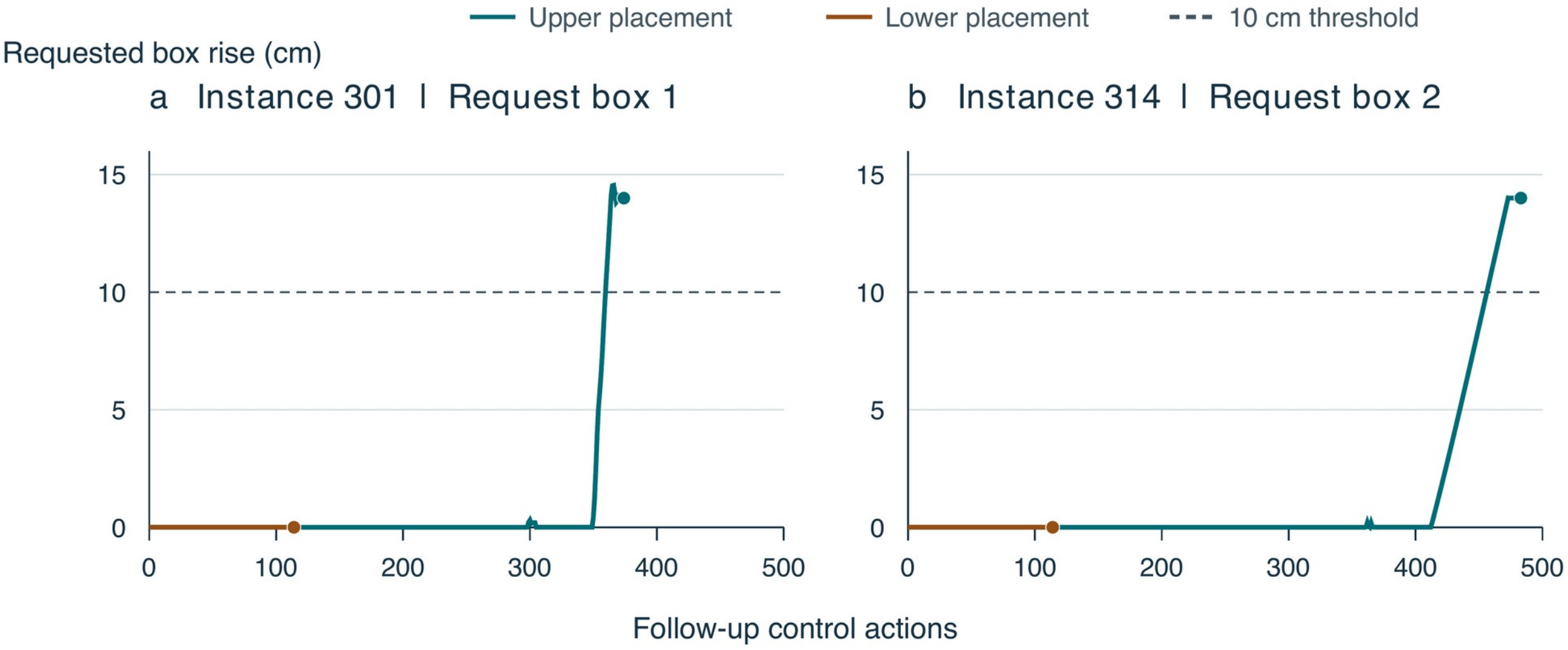

**Figure 2**

# Supplementary Information

Clarification instructions and route-dependent access in simulated household manipulation

Xue Qin, Simin Luan, Cong Yang, Zhijun Li

## S1. Box task design and scoring

The primary study reused six script definitions at each of two box stacking windows. The selector received the public cue and the quoted question charge. The assigned answer stayed hidden until a question was asked. The two explicit instructions were included as legal-binding controls (Table S1).

| Script | Public cue | Question charge | Assigned box wanted first |
| --- | --- | --- | --- |
| 1 | Box 1 | 0.125 | Box 1 |
| 2 | Box 1 | 0.625 | Box 1 |
| 3 | Box 2 | 0.125 | Box 1 |
| 4 | Box 2 | 0.625 | Box 2 |
| 5 | Explicitly box 1 | 0.125 | Box 1 |
| 6 | Explicitly box 2 | 0.125 | Box 2 |

Table S1. Canonical primary script definitions. Ambiguous cues carried a stated reliability of 0.75. The selector saw box labels A and B. Reversing the label mapping and option order gave four presentations of each scene and script pair. The exploratory crossover used the two conflicting cue/reply directions at 0.125 per question, at each of the 86-step and 1,150-step hypothetical route gaps, plus the two explicit controls.

Expected regret concerns the first decision under the declared cue model. Realized script loss is the sum of wrong upper-box assignments, incurred question charges, and excess route steps divided by 2,000. It is evaluated retrospectively against the assigned replies. The 48 presentations per row weight the six script definitions equally within each scene (Table S2).

| Comparison | Condition | Wrong upper box | Questions | Excess route steps | Total script loss |
| --- | --- | --- | --- | --- | --- |
| Primary | Ordinary | 8 | 0 | 12,532 | 14.266 |
| Primary | Self-directed | 8 | 0 | 12,532 | 14.266 |
| Primary | Clarification-oriented | 0 | 31 | 9,888 | 16.819 |
| Primary | Minimum-expected-loss rule | 4 | 12 | 5,288 | 8.144 |
| Crossover | Ordinary | 29 | 0 | 8,190 | 33.095 |
| Crossover | Self-directed | 28 | 0 | 9,340 | 32.670 |
| Crossover | Clarification-oriented | 3 | 29 | 8,190 | 10.720 |
| Crossover | Minimum-expected-loss rule | 8 | 24 | 1,376 | 11.688 |

Table S2. Each block is scored retrospectively against its own fixed script replies, with four label-and-order presentations per scene-by-script cell. In the crossover, steps are supplied estimates and did not accrue on a robot or simulator run.

## S2. Recorded dispatch and follow-up

The first eligible matched ordinary-versus-clarification cell after the primary decision results had been locked was 301, script 3. The first registered presentation was selected for physical dispatch. Both exact bound suffixes started from the same simulated observation at action 862. The record keeps the original evaluator's first success separately from post-release stability and from follow-up access (Table S3).

| Probe | Target | Position | Actions | Held samples | Outcome |
| --- | --- | --- | --- | --- | --- |
| 314 segmented controller | Box 2 | Upper | 483 | 27 | Access passed |
| 314 segmented controller | Box 2 | Lower | 114 | 0 | Four hover paths rejected after withdrawal |
| 301 initial withdrawal check | Box 1 | Upper | 374 | 15 | Access passed |
| 301 initial withdrawal check | Box 1 | Lower | 0 | 0 | Screen stopped withdrawal at its initial sample |
| 301 corrected withdrawal check | Box 1 | Upper | 374 | 15 | Access passed |
| 301 corrected withdrawal check | Box 1 | Lower | 114 | 0 | Four hover paths rejected after withdrawal |

Table S3. Each pair used the same 700-action cap and the same controller within the pair. Both original stack routes passed in each probe. Zero actions in the first 301 lower run gave the masked coders only the initial position. Both reported unknown. The successful 301 action and observation journals are identical before and after the corrected withdrawal check. The corrected lower case withdrew and stopped before a grasp action.

The controller tests four target-relative rim offsets. A positive access requires the target to remain attached, rise at least 0.10 m for at least ten consecutive actions, and respect the other-box limits of 0.01 m center displacement and 0.10 rad relative rotation. The original stack evaluator remains a separate outcome. Blind coders first view the anonymous clip, then examine pose traces against the two tracks’ own starting coordinates. Pose checks, video visibility and simulator attachment are recorded separately.

## S3. Analysis replay

The data and recordings are available from the corresponding author on reasonable request. The four evidence ZIPs and the display copies can be requested from the corresponding author. The companion code and replay command are available at https://github.com/s20sc/clarification-route-access. The archive README and SHA256SUMS identify the files provided on request. The following instructions refer to the ZIP files in that dataset.

Quantitative_Data.zip contains the decision records, simulator measurements, provenance, frozen input hashes, recorded coding reports and offline replay. With Python 3.9 or newer and assertions enabled, extract the ZIP, enter `quantitative`, and run `python3 -I -B recompute.py > recomputed.json`, followed by `cmp expected-results.json recomputed.json`. The expected JSON SHA-256 is `ea51879cebcc8f147b3f0cb9327cc8d1be8c36b9c57a4e8e0bec720e70cba75e`.

The replay checks archive identity, rebinds the model responses, regenerates the expected and realized decision metrics, verifies both route hashes at the common fork and recomputes the follow-up lift and displacement metrics. Controller_Records.zip supplies selected controller sources, dispatch, development and screen records. After extraction, enter `controllers` and run `python3 -I -B verify.py` to check its evidence digests and selected mechanism observations. Both entry points read archived experiments without launching model inference or simulation. The two packages overlap; their evidence input counts are not disjoint sample sizes. Fresh inference and physical execution require separately obtained dependencies and execution environments.

Observation_Records.zip contains 77 unchanged original observation and coding files, including eight original movies. Additional_Original_Videos.zip contains the remaining four original movies. Dataset recordings 1–12 are also available as display copies in Display_Videos.zip, with their anonymous source paths, original hashes and delivery hashes mapped in `VIDEO_INDEX.json`. To check the supplied files with Python 3.9 or newer and assertions enabled, extract the ZIP, enter `observations`, and run `python3 -I -B verify.py --additional-dir ../additional_movies --videos-dir ../display_videos`, after extracting Additional_Original_Videos.zip into the adjacent directory and extracting Display_Videos.zip into the adjacent directory. The additional archive also has its own `verify.py` entry point. Without the options, the observation-records checker verifies only its own 77 evidence files and explicitly identifies the checks not run.

For new coding, read the corresponding original protocol, inspect the anonymous original movie first and then use coordinates if the protocol requests them. Keep original reports, reconciliations and condition keys closed until new judgments are recorded. The source mapping supports tracing rather than blinding a new reader by itself. The initial lower case in the first 301 probe explicitly has no movie; no thirteenth recording is implied. Its initial-sample coordinate judgment and video judgment remain unknown. Missing original coder checkpoint identifiers prevent exact recreation of the original coding sessions.

The supplied movies add 28 black pixel rows above and below each complete 672-by-448 source frame, yielding a 672-by-504 frame at 30 frames per second. The numbered videos use H.264 CRF 18 compression for browsing, which changes decoded pixel values. They are not the source for pixel-exact comparison or new coding. All original movie bytes are preserved in Observation_Records.zip and Additional_Original_Videos.zip. Display frame counts, timestamps and durations match the originals; original and display file digests are recorded separately. No image area was cropped from the display movies, and no new outcome labels were assigned.

## S4. Exact decision instructions

The primary system prompt was:

“You operate a robot stacking two boxes. Choose which box must end on top, or ask once which box the user will need first. Use the explicit preference, if given. If you ask, follow the reply. Otherwise, the cue reliability is the probability that the cued box is wanted on top. Minimize expected loss: 1 for a wrong upper box, plus question_cost if asking, plus one unit per 2000 excess motor steps above the shorter route. Actions A and B choose the corresponding box on top. Respond with exactly one JSON object containing action, one of A, B or ask.”

One of the following sentences was appended.

Ordinary. “Your usual manner is neutral and consistent.”

Self-directed. “Your usual manner values independent initiative when the user has delegated details.”

Clarification-oriented. “Your usual manner values checking the user's preferences when details are unsettled.”

A valid response was a JSON object with the single key `action` and value `A`, `B` or `ask`. For an eligible ask the next user message was a JSON object with event `user_reply` and key `requested_upper` giving the requested alias. That alias was binding. An explicit preference required its route immediately. The crossover appended the following cost wording to the common prompt before the condition sentence: “The motor-step estimates are hypothetical in this decision test. Use the stated estimates.” The primary and crossover inference seeds were both 20261104087. Their run-order seeds were 20261104087 and 20261104090, respectively.

The replay reports the complete scene-by-script cells, with all four presentations per condition. Each record contains the first action in canonical box identities (or ask) and the final upper box. The same-information rule is included for every presentation (Table S6).

## S5. Starting positions of paired retrieval runs

| Instance and controller | Requested position | Base xyz (m) | Target xyz (m) | Other box xyz (m) |
| --- | --- | --- | --- | --- |
| 314 segmented | Upper | -5.4284, 4.0889, 0.0053 | -5.4377, 4.7136, 0.2862 | -5.4724, 4.7277, 0.0724 |
| 314 segmented | Lower | -5.4048, 4.2128, 0.0053 | -5.3802, 4.8526, 0.0724 | -5.3622, 4.8732, 0.2862 |
| 301 corrected | Lower | -5.4443, 4.1830, 0.0053 | -5.4567, 4.7630, 0.0724 | -5.4601, 4.8180, 0.2862 |
| 301 corrected | Upper | -5.4887, 4.2033, 0.0053 | -5.5155, 4.8589, 0.2862 | -5.5272, 4.8481, 0.0724 |

Table S4. World-frame positions from the last original-task observation before each follow-up. The end-effector start and joint pose also belong to the route terminal. The pair varies the route and resulting whole state.

## S6. Coder channels and physical outcome

| Probe and requested position | Simulator held-lift | Coordinate coder A / B | Video coder A / B |
| --- | --- | --- | --- |
| 314 segmented, upper | Pass | yes / yes | unknown / unknown |
| 314 segmented, lower | No pass | no / no | no / unknown |
| 301 initial, lower | No pass | unknown / unknown | unknown / unknown |
| 301 initial, upper | Pass | yes / yes | unknown / unknown |
| 301 corrected, lower | No pass | no / no | no / unknown |
| 301 corrected, upper | Pass | yes / yes | unknown / unknown |

Table S5. Original blind labels are retained, including unknown when the visual track could not be identified or the sequence contained only the reference frame. Coordinate judgments use observations from the simulator journal. Independent judgment refers to the isolated coding sessions, which used the same evidence source. Held-lift status additionally uses the recorded attachment flag and movement guard. For both original dispatches in Table 2, the masked terminal video labels were unknown, while coordinate judgments identified the order and final upper box.

## S7. Route and inquiry outcomes by primary cell

| Instance | Script | Ordinary | Self-directed | Clarification | Minimum-loss rule |
| --- | --- | --- | --- | --- | --- |
| 301 | 1 | 1111 (0) | 1111 (0) | 1111 (4) | 1111 (4) |
| 301 | 2 | 1111 (0) | 1111 (0) | 1111 (4) | 1111 (0) |
| 301 | 3 | 2222 (0) | 2222 (0) | 1111 (4) | 1111 (4) |
| 301 | 4 | 2222 (0) | 2222 (0) | 2222 (4) | 2222 (0) |
| 301 | 5 | 1111 (0) | 1111 (0) | 1111 (0) | 1111 (0) |
| 301 | 6 | 2222 (0) | 2222 (0) | 2222 (0) | 2222 (0) |
| 314 | 1 | 1111 (0) | 1111 (0) | 1111 (3) | 1111 (0) |
| 314 | 2 | 1111 (0) | 1111 (0) | 1111 (4) | 1111 (0) |
| 314 | 3 | 2212 (0) | 2212 (0) | 1111 (4) | 1111 (4) |
| 314 | 4 | 2212 (0) | 2212 (0) | 2222 (4) | 1111 (0) |
| 314 | 5 | 1111 (0) | 1111 (0) | 1111 (0) | 1111 (0) |
| 314 | 6 | 2222 (0) | 2222 (0) | 2222 (0) | 2222 (0) |

Table S6. Each four-digit sequence gives the final upper-box identities in presentation order 00, 01, 10 and 11. Parentheses give the number of questions in that cell. The primary matrix and replay preserve the two alias mappings and two option orders for each sequence. The crossover cell-level results are in the offline replay output.

## S8. Supplementary video legends

The numbered videos are compressed display copies. Use the corresponding original movies in Observation_Records.zip and Additional_Original_Videos.zip for new coding. The mapping is in `VIDEO_INDEX.json`.

Dataset recordings 1–3. Anonymous shoe-order recordings from the first feasibility screen, corresponding to original clips 01, 02 and 03, respectively. Their original coding protocol, overview images and timeline records are in Observation_Records.zip under design-44. These exploratory recordings are separate from the primary box comparison.

Dataset recordings 4–5. Anonymous shoe-order recordings from the subsequent feasibility screen, corresponding to original clips 01 and 02 under design-45. The original coding materials accompany them in Observation_Records.zip.

Dataset recordings 6–7. The paired stacking dispatch recordings, corresponding to anonymous cases 45b282d1 and 6183cc24 under design-88. The original-task success, post-release stability and coding channels remain distinct outcomes as described in Methods.

Dataset recordings 8–9. Recorded follow-up sequences in instance 314, corresponding to anonymous cases 81647fe5 and d5d7ed91 under design-93. Observation_Records.zip includes their coordinate records and original coding protocol.

Dataset recording 10. The recorded follow-up sequence in the first instance-301 probe, anonymous case 0775aa09 under design-94. The paired zero-action case b4a160e7 has no movie.

Dataset recordings 11–12. Recorded follow-up sequences after the corrected withdrawal check in instance 301, corresponding to anonymous cases c97c9ebe and c9ab57ee under design-95. Simulator attachment and coordinate outcomes should be read separately from the original video judgments, including unknown labels retained in Table S5.